\documentclass{article}
\usepackage{iclr2027_arxiv,times}
\usepackage[T1]{fontenc}
\usepackage[utf8]{inputenc}
\usepackage{amsmath,amssymb,booktabs,array,graphicx}
\usepackage{xcolor}
\usepackage{hyperref}
\usepackage{xurl}
\usepackage{placeins}
\usepackage{capt-of}
\usepackage[normalem]{ulem}

\newcommand{\model}{TCR-ARM}
\newcommand{\acr}[1]{\uline{\textbf{\upshape #1}}}
\newcommand{\sg}{\operatorname{sg}}
\newcommand{\Attn}{\operatorname{Attn}}
\newcommand{\LN}{\operatorname{LN}}
\newcommand{\MSE}{\operatorname{MSE}}
\newcommand{\tabhead}[1]{\begin{tabular}[c]{@{}c@{}}#1\end{tabular}}

\newcommand{\projecturl}{https://zhushil.github.io/tcrarm/}

\title{\textbf{\upshape TCR-ARM}: \acr{T}actile \acr{C}ontext \acr{R}epresentation and \acr{A}ction \acr{R}efinement for Contact-Rich Robotic \acr{M}anipulation}

\author{%
\textbf{Shilin Zhu}$^{1,2,\dagger}$, \textbf{Xincheng Yang}$^{2,\dagger}$, \textbf{Haonan Jiang}$^{2,\dagger}$, \textbf{Hang Sheng}$^{2,3}$, \textbf{Jingyi Wu}$^{3}$,\\[1.5pt]
\textbf{Boyan Li}$^{1,2}$, \textbf{Qingdong Xu}$^{4}$, \textbf{Chengpeng Quan}$^{4}$, \textbf{Zhengxue Cheng}$^{1}$, \textbf{Daolin Ma}$^{1,2,*}$\\[4pt]
{\small $^{1}$Shanghai Jiao Tong University \quad $^{2}$Xense Robotics \quad $^{3}$Fudan University}\\
{\small $^{4}$Northeastern University \qquad \footnotesize $^{\dagger}$Equal contribution. \enspace $^{*}$Corresponding author.}\\[3pt]
{\small Project Page: \href{\projecturl}{\texttt{\projecturl}}}%
}

\hypersetup{
  colorlinks=true,
  linkcolor=black,
  citecolor=black,
  urlcolor=blue!60!black,
  pdftitle={TCR-ARM: Tactile Context Representation and Action Refinement for Contact-Rich Robotic Manipulation},
  pdfauthor={Shilin Zhu, Xincheng Yang, Haonan Jiang, Hang Sheng, Jingyi Wu, Boyan Li, Qingdong Xu, Chengpeng Quan, Zhengxue Cheng, Daolin Ma}
}

\begin{document}
\maketitle

\begin{figure}[!ht]
\centering
\includegraphics[width=0.95\linewidth]{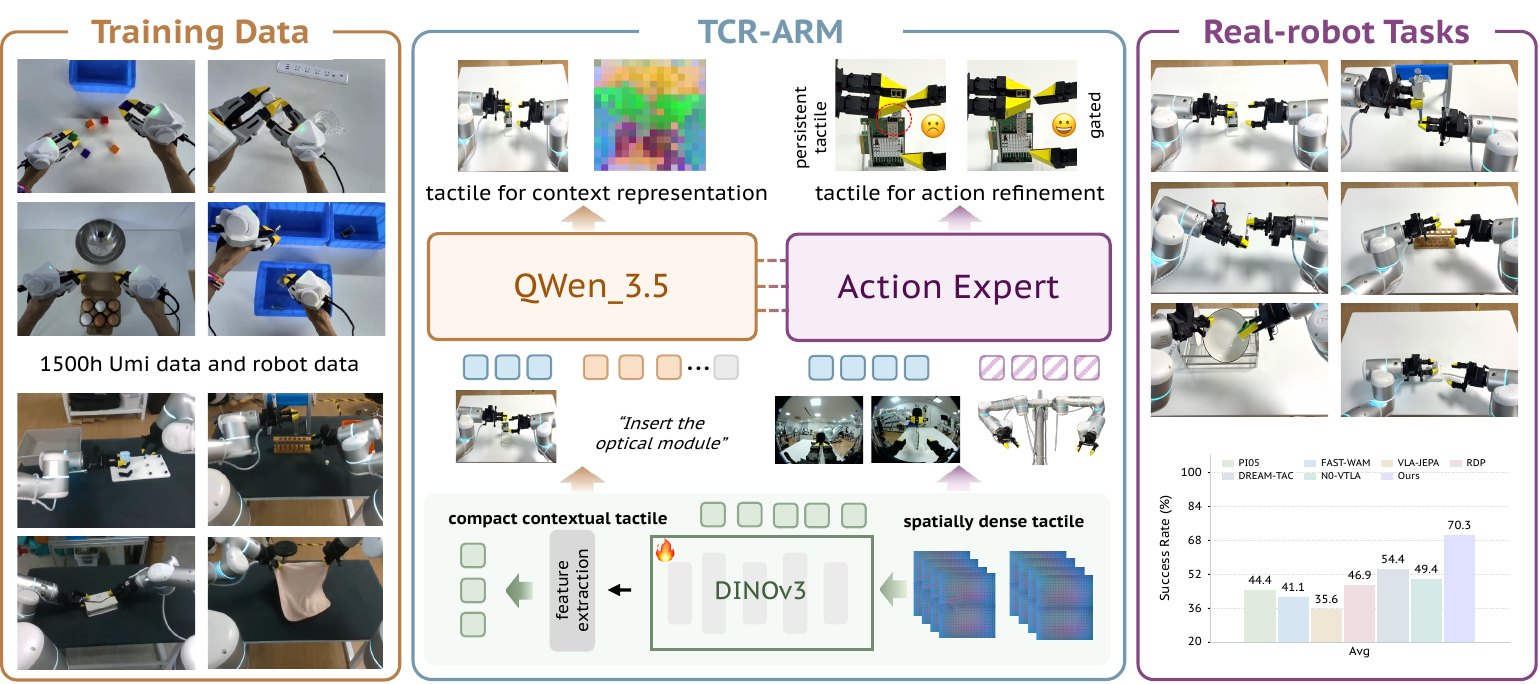}
\vspace{-4pt}
\caption{\textbf{Overview.} Left: 1,500 hours of UMI and robot data support tactile pretraining. Center: a shared encoder provides compact tactile context for action conditioning in the VLM and spatially dense tactile features for gated updates to wrist visual features, supporting selective local action refinement. Unregulated dense refinement can introduce unnecessary action corrections, motivating adaptive regulation of these updates. Right: evaluation across six real-world contact-rich manipulation tasks; \model{} achieves 70.3\% average success, compared with 54.4\% for the strongest evaluated baseline.}
\label{fig:teaser}
\vspace{-8pt}
\end{figure}
\FloatBarrier

\begin{abstract}
Contact-rich robotic manipulation depends on touch to resolve contact states that vision alone may fail to reveal. Yet tactile information should not influence control uniformly. Persistent tactile context can represent contact state and interaction progress, whereas tactile-driven local action refinement should be applied selectively. We present \model{}, a vision-language-action policy that realizes this distinction through two tactile interfaces derived from a shared encoder. Compact tactile representations support future latent prediction and provide persistent VLM context for action generation, while spatially dense tactile features adaptively update wrist visual tokens through a learned gate to support local action refinement. Training with both routes always enabled does not explicitly train context to support control without refinement. We therefore introduce route-aware tactile pretraining (RAT), which samples no-tactile, context-only, and full-tactile routes to train tactile context representations with and without tactile-driven action refinement, retaining context whenever refinement is enabled. After pretraining on 1,500 hours of tactile manipulation data and post-training with 100 demonstrations per task, \model{} achieves 70.3\% average success across six real-world contact-rich robotic manipulation tasks, outperforming the strongest evaluated baseline by 15.9 percentage points. RAT further improves average success by 10.9 percentage points over full-tactile-only training.
\end{abstract}
\clearpage

\section{Introduction}
\label{sec:intro}
Vision-language-action (VLA) models combine pretrained vision-language knowledge with action learning for instruction-conditioned manipulation \citep{rt2,pi0,pi05,openvla}. Yet recognizing an object and approaching its target pose do not fully determine the motion required after contact. Visually similar insertion configurations can correspond to smooth engagement or a blocked edge, and grasped objects can slip before their displacement becomes visible. Tactile sensing observes the contact interface, supplying information that external images may miss \citep{gelsight}. Manipulation policies thus need tactile feedback to resolve ambiguous contact states and guide contact-rich manipulation.

Existing policies use touch for contextual understanding or action generation. Semantic or contact-gated tokens supply contact context \citep{omnivtla,tacvla}, while visual feature modulation \citep{tacfilm} and dedicated tactile experts or control branches \citep{trex,vlatouch} influence action generation. Prior work also combines both interfaces \citep{vlatouch,taccorl} and learns predictive visual or tactile dynamics \citep{dreamtac,n0twam}. Adaptive injection and residual correction further regulate tactile influence \citep{atvla,restacvla,vitar}. Our focus is how to maintain tactile context while selectively applying local updates and training the two interfaces for these distinct roles.

During insertion, tactile feedback distinguishes smooth engagement from a blocked edge and guides local correction. After release, the absence of contact still indicates interaction progress, while weak or irrelevant tactile feedback can induce unnecessary corrections that disrupt withdrawal. Thus, touch remains useful for understanding contact state and interaction progress even when local action refinement is unnecessary. This motivates persistent tactile context representation with selectively applied tactile-driven local action refinement. The contextual representation supplies tactile input to the vision-language model (VLM) for action generation and receives auxiliary future-prediction supervision during training.

\model{} implements this distinction with two tactile interfaces derived from a shared encoder, with spatial granularities chosen for their respective roles (Figure~\ref{fig:teaser}). A \emph{compact contextual tactile representation} provides persistent tactile context in the VLM and conditions auxiliary future visual latent prediction. A \emph{spatially dense tactile representation} retains local contact structure for action refinement. Wrist visual tokens query this representation, while a wrist-visual-conditioned gate weights the resulting updates before they condition the action expert. The tactile contribution to action refinement can therefore vary with wrist visual context, while compact tactile context remains available throughout full-tactile control.

A learnable gate regulates the strength of tactile updates on an enabled refinement route. Training both routes jointly does not require the contextual route to support action generation without refinement. We therefore introduce \emph{route-aware tactile pretraining} (RAT), which uniformly samples no-tactile, context-only, and full-tactile routes. Training context without refinement, while retaining it whenever refinement is enabled, encodes an asymmetric dependency between the routes. Both interfaces remain enabled during post-training and deployment. Our contributions are as follows:

\begin{itemize}
    \item We introduce \model{}, a VLA policy that coordinates persistent tactile context and selective local refinement through complementary interfaces and RAT. A wrist-visual-conditioned gate regulates dense tactile updates independently of compact context availability. RAT trains context with and without refinement while retaining context whenever refinement is enabled during pretraining.
    \item Across six real-world contact-rich robotic manipulation tasks, \model{} achieves 70.3\% average success, exceeding the strongest evaluated baseline by 15.9 percentage points. Controlled ablations examine the interfaces and their training, with RAT improving success by 10.9 percentage points over full-tactile-only training.
\end{itemize}

\section{Related Work}
\label{sec:related}
\paragraph{Generalist policies and action learning.}
RT-2 and OpenVLA transfer visual-language knowledge to robot control \citep{rt2,openvla}; $\pi_0$ and $\pi_{0.5}$ extend this direction with continuous actions and heterogeneous training data \citep{pi0,pi05}. Action chunking and diffusion model action sequences \citep{act,diffusionpolicy}, while flow matching supports continuous generation \citep{flowmatching} and UMI supports portable demonstration collection \citep{umi}. \model{} coordinates tactile context and local action refinement within a VLA policy.

\paragraph{Tactile representations and fusion.}
Self-supervised learning uses joint visual and haptic observations, human-collected visual-tactile pairs, and large tactile datasets to learn contact representations \citep{makingsense,touchandgo,sparsh}. UniTouch and AnyTouch further study cross-modal and cross-sensor alignment \citep{unitouch,anytouch}. Within VLAs, OmniVTLA and TacVLA provide semantic-aligned or contact-aware tactile fusion, while TacFiLM modulates visual features with touch \citep{omnivtla,tacvla,tacfilm}. In \model{}, a shared encoder supplies both interfaces, and their spatial resolutions follow their roles: compact features provide persistent VLM context, and dense features support gated local refinement.

\paragraph{Tactile feedback and adaptive control.}
Tactile-VLA combines tactile reasoning with hybrid position-force control \citep{tactilevla}. Hierarchical feedback and tactile experts support reactive execution \citep{vlatouch,rdp,trex}, and TacCoRL uses contact-gated tactile tokens in both shared context and action conditioning \citep{taccorl}. AT-VLA adaptively injects tactile feedback into the action expert \citep{atvla}; ResTacVLA gates residual tactile representations using visual uncertainty \citep{restacvla}; ViTaR scales bounded action corrections above a frozen VLA \citep{vitar}. In \model{}, wrist visual tokens retrieve dense tactile features, and a wrist-conditioned gate weights their updates independently of compact VLM context availability. RAT coordinates these interfaces during training.

\paragraph{Predictive learning and tactile route training.}
V-JEPA 2.1 learns dense video representations through self-supervised prediction \citep{vjepa}. Fast-WAM jointly trains video and action prediction, while VLA-JEPA uses future latent supervision \citep{fastwam,vlajepa}. Dream-Tac models future visual and tactile observations with actions \citep{dreamtac}. N$_0$-TWAM learns tactile dynamics and applies whole-modality dropout during post-training; N$_0$-VTLA supplies predictive tactile tokens to the action expert outside the VLM prefix \citep{n0twam,n0vtla}. Modality dropout also has broader precedents \citep{moddrop}. Future prediction supervises our contextual route, while RAT constrains route availability during training. With these two interfaces, whole-modality dropout does not train context separately from refinement. Independent route dropout permits refinement without context. RAT instead encodes their asymmetric dependency, complementing adaptive weighting within an active route.

\section{Method}
\label{sec:method}
\begin{figure}[!ht]
\centering
\includegraphics[width=\linewidth]{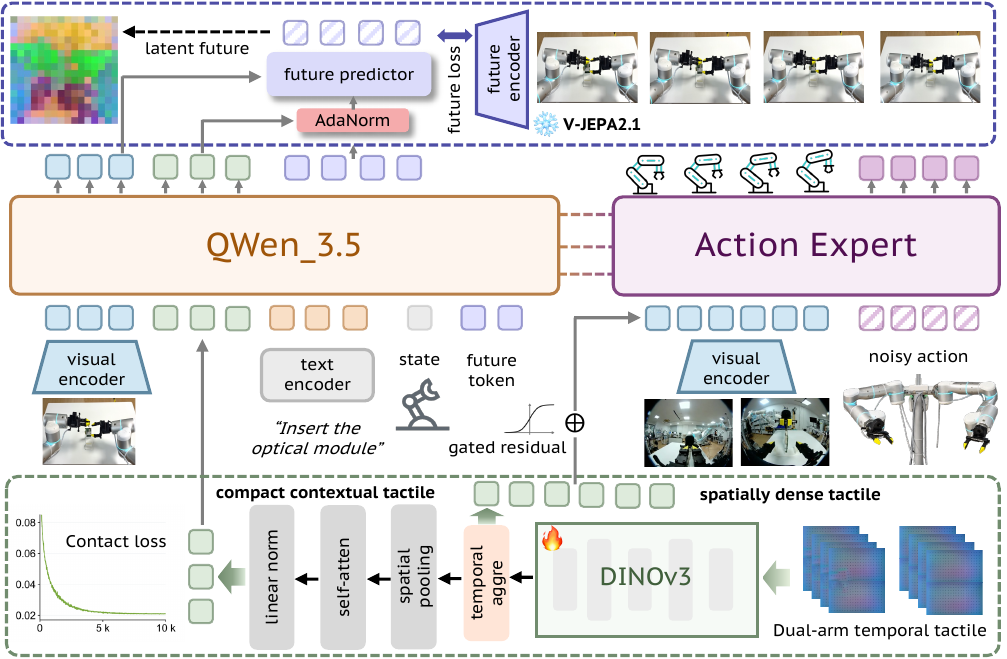}
\caption{\model{} Architecture. Compact tactile representations provide VLM context and condition future prediction, while spatially dense representations support gated local action refinement. RAT controls route availability during pretraining. Auxiliary modules are inactive at deployment.}
\label{fig:pipeline}
\end{figure}

\model{} uses a shared encoder to produce a compact contextual tactile representation for persistent VLM context and a spatially dense tactile representation for selective local action refinement (Figure~\ref{fig:pipeline}).

\subsection{Architecture Overview}
\label{sec:architecture}

\paragraph{Policy backbone.}
At control time $t$, the observation is $o_t=(\ell,I_t^h,I_t^w,s_t,T_t)$: a language instruction, a head-camera image, bilateral wrist-camera images, robot state, and bilateral tactile histories. The policy generates an action chunk $A_t\in\mathbb{R}^{H\times d_a}$ with $H=40$ and $d_a=20$. Each arm uses a 10-dimensional end-effector action: 3 position coordinates, a 6D rotation representation, and 1 gripper value. A Mixture-of-Transformers backbone combines a QWen3.5-2B VLM with a continuous action expert. Head visual, language, state, compact tactile, and future task tokens form the VLM prefix; wrist visual tokens enter the action expert alongside noisy action tokens. Shared attention lets the action expert read the prefix, while the prefix cannot read noisy actions.

\paragraph{Shared tactile encoder.}
A shared encoder initialized from DINOv3 ViT-B/16 \citep{dinov3} is optimized jointly with the policy. Each side $r\in\{L,R\}$ supplies the current tactile image and three preceding frames. Let $F_k^r$ denote patch features at relative time $k\in\{-3,-2,-1,0\}$. We add relative-time embeddings, $\widetilde F_k^r=F_k^r+e_k$, and concatenate the four frames into $\widetilde F_{\mathrm{hist}}^r$. Current-frame queries attend over this history:
\begin{equation}
D^r=\Attn\left(Q_t(\widetilde F_0^r),K_t(\widetilde F_{\mathrm{hist}}^r),V_t(\widetilde F_{\mathrm{hist}}^r)\right),\qquad
C^r=\operatorname{Transformer}^{(2)}\left(\operatorname{Pool}_{2\times2}(D^r)\right).
\label{eq:encoder}
\end{equation}
Invalid frames and patches are masked. $D^r$ preserves the current query grid, while spatial pooling and two Transformer blocks produce compact tokens $C^r$. With $128\times128$ tactile images, bilateral concatenation gives 128 spatially dense tokens $D$ and 32 compact tokens $C$, projected to their receiving modules' dimensions.

\subsection{Tactile Context Representation and Action Refinement}
\label{sec:routes}

\paragraph{Compact contextual tactile representation.}
We summarize tactile information through spatial pooling and incorporate the resulting compact representation into the VLM prefix:
\begin{equation}
P=[Z^h;C;E_\ell(\ell);E_s(s_t);Q_f],
\label{eq:prefix}
\end{equation}
where $Z^h$ denotes head visual tokens, $E_\ell$ and $E_s$ embed language and state, and $Q_f$ contains future task tokens used for auxiliary supervision (Section~\ref{sec:training}). Under causal attention, future task tokens can attend to preceding visual, tactile, language, and state tokens to support future prediction. During full-tactile control, this interface remains available independently of the refinement gate.

\paragraph{Spatially dense tactile representation.}
We retain the spatially dense tactile representation for selective local action refinement. Wrist visual tokens $W$ retrieve tactile content through cross-attention, weighted by a wrist-visual-conditioned gate. With normalized features $\overline W$ and $\overline D$, the update is
\begin{align}
R(W,D)&=W_o\left[
\Attn\left(Q(\overline W),K(\overline D),V(\overline D)\right)
\odot\sigma\left(G(\overline W)\right)
\right], \label{eq:residual}\\
\widetilde W&=W+m_rR(W,D),\qquad m_r\in\{0,1\}.
\label{eq:gate}
\end{align}
The sigmoid gate weights each token and channel before output projection, and the updated wrist tokens condition the action expert. We zero-initialize $W_o$, mask invalid tactile tokens, and bypass refinement when none are valid. The binary $m_r$ controls route availability during training; the learned gate regulates updates on an enabled route using wrist appearance rather than explicit contact labels.

\subsection{Route-Aware Tactile Pretraining}
\label{sec:rat}

RAT complements the separation of persistent context and selective refinement by controlling their joint availability during pretraining. Full-tactile-only training always presents both routes together, without explicitly training context-based control when dense refinement is unavailable. RAT addresses this by sampling no-tactile, context-only, and full-tactile routes. Let $m_c$ and $m_r$ control the context and refinement routes:
\begin{equation}
m=(m_c,m_r)\sim\operatorname{Uniform}(\mathcal S),\qquad
\mathcal S=\{(0,0),(1,0),(1,1)\}.
\label{eq:rat}
\end{equation}
The joint constraint $m_r\leq m_c$ retains context whenever refinement is enabled, while $(1,0)$ trains context without dense refinement. In this state, tactile information can condition actions only through the VLM prefix, training its contribution independently of dense tactile updates. Whole-modality dropout lacks this context-only state, and independent route dropout does not enforce the constraint.

The no-tactile state masks tactile prefix slots, zeros tactile conditioning for future prediction, and disables refinement. The context-only state retains tactile context with $m_r=0$, while the full-tactile state enables both routes. Sensor-validity masks remain active in every state. Post-training and deployment use $(1,1)$, with the learned gate regulating action refinement.

\subsection{Training and Deployment}
\label{sec:training}

\paragraph{Auxiliary supervision.}
Future visual latent prediction provides an auxiliary learning signal for the compact contextual tactile representation. A frozen V-JEPA 2.1 encoder \citep{vjepa} maps head-camera frames at $t+10$, $t+20$, $t+30$, and $t+40$ to a target $Y^*$, aligning the endpoint with the 40-step action chunk. Sixteen future task tokens $Q_f$, obtained by grouped pooling of learnable predictor queries, enter the VLM. Attention pooling over valid contextual tactile hidden states gives $c=\operatorname{AttnPool}(H_C)$. Following feature-wise affine conditioning \citep{film}, two learned mappings modulate the predictor's output queries $q$:
\begin{equation}
\widetilde q=(1+\gamma(c))\odot\LN(q)+\beta(c).
\label{eq:adaption}
\end{equation}
The modulated queries attend to head visual and future task hidden states to predict $\widehat Y$. Head visual hidden states are detached at the prediction-head input, while tactile and future task hidden states retain gradients. The auxiliary loss thus provides predictive supervision to the VLM tactile and future task representations.

Binary contact-state supervision further guides the shared encoder. A contact head reads globally pooled $C^r$ and predicts $p_c^r$ for label $y_c^r\in\{0,1\}$. With valid-label mask $M_c^r$ and $N_c=\max(1,M_c^L+M_c^R)$, its loss is
\begin{equation}
\mathcal L_c=-\frac{1}{N_c}\sum_{r\in\{L,R\}}M_c^r
\left[y_c^r\log p_c^r+(1-y_c^r)\log(1-p_c^r)\right].
\label{eq:contact_loss}
\end{equation}
It averages over valid labeled sides and is zero when neither side has a valid label. This supervision remains active in all RAT states whenever valid labels exist.

\paragraph{Joint learning objective.}
Given a demonstrated action chunk $A^*$, Gaussian noise $\epsilon$, and noise level $\tau\in[0,1]$, conditional flow matching \citep{flowmatching,pi0} uses
\begin{equation}
A_\tau=(1-\tau)A^*+\tau\epsilon,\quad
u^*=\epsilon-A^*,\quad
\mathcal L_a=\MSE_{M_a}\left(v_\theta(A_\tau,o_t,\tau;m),u^*\right).
\label{eq:flow}
\end{equation}
Writing $\MSE_M$ for the mean squared error over valid elements, the joint pretraining objective is
\begin{equation}
\mathcal L_{\mathrm{pre}}=
\mathbb E_{\mathcal D_{\mathrm{pre}},m,\tau,\epsilon}
\left[
\mathcal L_a+
\lambda_f\MSE_{M_f}(\widehat Y,\sg(Y^*))+
\lambda_c\mathcal L_c
\right],
\label{eq:loss}
\end{equation}
where $M_a$ and $M_f$ mask valid actions and future targets.

\paragraph{Training protocol and deployment.}
Pretraining uses 1,500 hours of tactile data across 128 tasks: 1,000 hours of UMI data and 500 hours of robot data, spanning organization, insertion and assembly, and fine manipulation. Each target task uses 100 tactile demonstrations for post-training with full tactile input and the same joint objectives. The post-training tasks and their demonstrations are excluded from our pretraining corpus. Action-prefix conditioning prepares the policy for real-time chunking (RTC), with action supervision restricted to the generated suffix \citep{rtc}. RTC overlaps execution with asynchronous generation of the next chunk; each request re-encodes the VLM prefix and reuses its attention keys and values during five Euler steps from $\tau=1$ to $0$. At deployment, tactile context and gated action refinement remain active, while the contact head, future predictor, and V-JEPA teacher are inactive.
\section{Experiments}
\label{sec:experiments}

\subsection{Evaluation Setup}
\label{sec:setup}
\paragraph{Tasks and metrics.}
We select six contact-rich real-world manipulation tasks on Flexiv Rizon4 robot arms: Wipe Plate, Attach Pipette Tip, Insert Optical Module, Cap Pen, Insert Test Tube, and Screw Light Bulb. These tasks cover sustained surface contact, attachment, insertion, and threaded assembly. Each method is evaluated over 20 trials per task and condition per seed. For key experiments, we train and evaluate each method with three random seeds and report the mean and standard deviation across seeds. Percentage-point gains are calculated from the reported rounded rates. Unless stated otherwise, success rates measure full-task completion, and the reported mean equally weights the six tasks.

\paragraph{Models and adaptation.}
\model{} uses the pretraining and post-training procedure in Section~\ref{sec:training}, including 100 tactile demonstrations per target task and full-tactile deployment. Each baseline is initialized from its officially released pretrained weights, post-trained using the same 100 demonstrations per target task, and evaluated under the same protocol. We compare against $\pi_{0.5}$ \citep{pi05}, Fast-WAM \citep{fastwam}, VLA-JEPA \citep{vlajepa}, RDP \citep{rdp}, Dream-Tac \citep{dreamtac}, and N$_0$-VTLA \citep{n0vtla}. These baselines span generalist, predictive, and tactile-informed policies. We also evaluate a variant initialized from pretrained QWen3.5-2B weights without training on our 1,500-hour tactile corpus (w/o pretrain). It applies RAT directly during post-training on only 100 demonstrations per target task.

\subsection{Main Results}
\label{sec:main_results}
\begin{table}[!t]
\caption{Task success rates (\%) across six real-world contact-rich manipulation tasks. Task rates are averaged across three random seeds.}
\label{tab:main}
\centering
\small
\setlength{\tabcolsep}{3pt}
\begin{tabular}{lccccccc}
\toprule
Method & \tabhead{Wipe\\Plate} & \tabhead{Attach\\Pipette Tip} & \tabhead{Insert\\Optical Module} & \tabhead{Cap\\Pen} & \tabhead{Insert\\Test Tube} & \tabhead{Screw\\Light Bulb} & Avg.\\
\midrule
$\pi_{0.5}$ & 31.7 & 18.3 & 30.0 & 55.0 & 73.3 & 58.3 & 44.4 $\pm$ 0.96\\
Fast-WAM & 18.3 & 30.0 & 21.7 & 50.0 & 73.3 & 53.3 & 41.1 $\pm$ 0.48\\
VLA-JEPA & 10.0 & 16.7 & 21.7 & 45.0 & 68.3 & 51.7 & 35.6 $\pm$ 0.96\\
RDP & 18.3 & 20.0 & 26.7 & 70.0 & 80.0 & 66.7 & 46.9 $\pm$ 0.48\\
Dream-Tac & 33.3 & 23.3 & 38.3 & 81.7 & 91.7 & 58.3 & 54.4 $\pm$ 0.48\\
N$_0$-VTLA & 25.0 & 20.0 & 35.0 & 66.7 & 83.3 & 66.7 & 49.4 $\pm$ 0.48\\
\midrule
\model{} (w/o pretrain) & 48.3 & 33.3 & 51.7 & 90.0 & 95.0 & 68.3 & 64.4 $\pm$ 0.48\\
\model{} & \textbf{60.0} & \textbf{43.3} & \textbf{58.3} & \textbf{91.7} & \textbf{98.3} & \textbf{70.0} & \textbf{70.3 $\pm$ 1.27}\\
\bottomrule
\end{tabular}
\end{table}

Table~\ref{tab:main} shows that \model{} achieves $70.3 \pm 1.27$\% average success, exceeding Dream-Tac ($54.4 \pm 0.48$\%), the strongest evaluated baseline, by 15.9 percentage points. It achieves the highest success rate on every task, with gains of 3.3 to 26.7 percentage points over each task's strongest baseline. Plate wiping and optical-module insertion show the largest gains, at 26.7 and 20.0 percentage points, respectively. Even without our tactile pretraining data, \model{} achieves $64.4 \pm 0.48$\% average success, exceeding Dream-Tac by 10.0 percentage points. The full pretraining setup adds a further 5.9 percentage points.

\begin{figure}[!t]
\centering
\includegraphics[width=\linewidth]{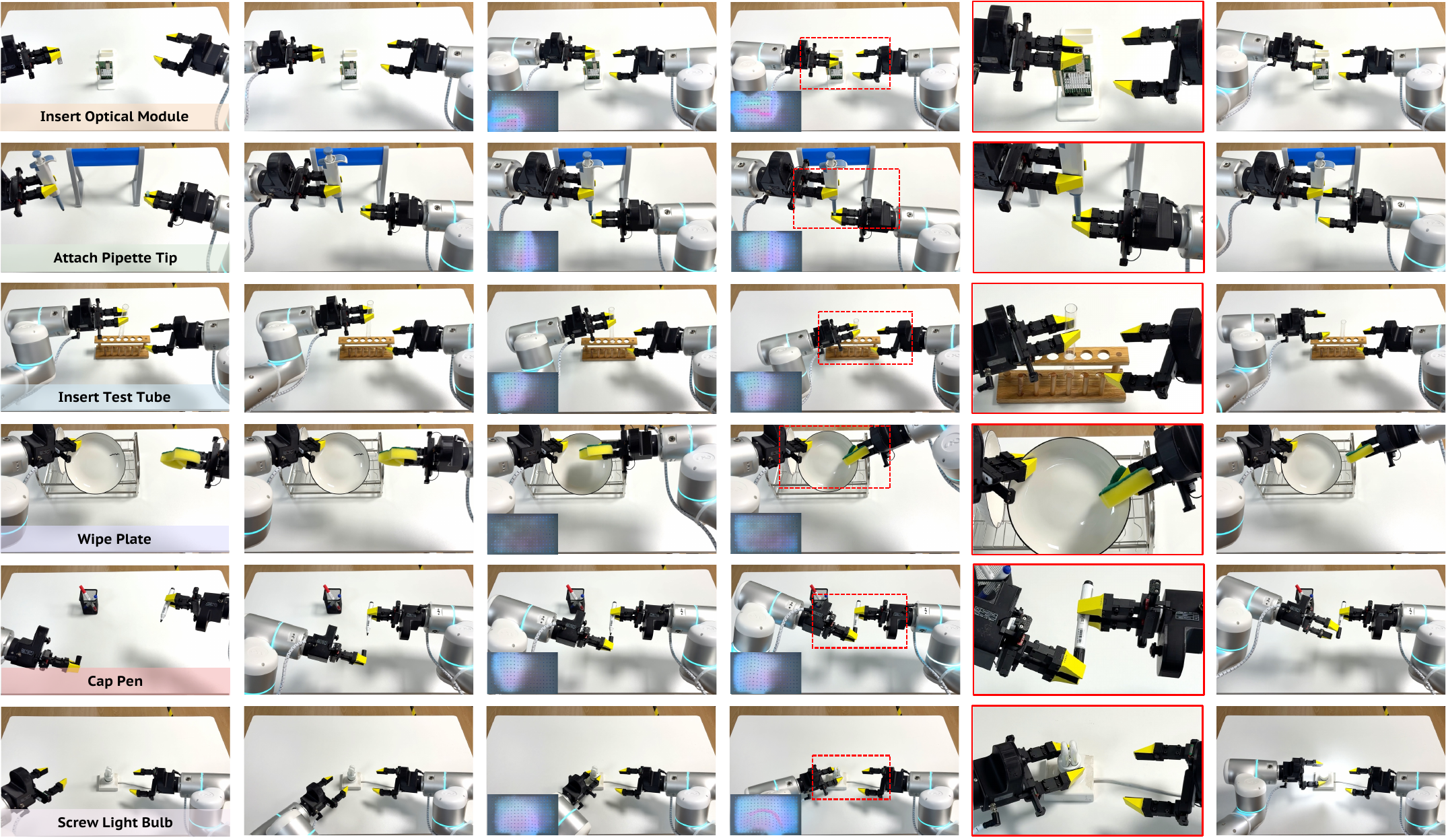}
\caption{Representative executions across six contact-rich tasks, showing robot observations and tactile insets at selected interaction stages. Red boxes identify contact regions enlarged in the fifth column, highlighting the local configurations involved in insertion, attachment, wiping, and threaded assembly.}
\label{fig:executions}
\end{figure}

Figure~\ref{fig:executions} shows representative executions across the six tasks, with enlarged contact regions and tactile insets. The following ablations examine how the two tactile routes and their training contribute to performance.

\subsection{Ablation of Tactile Routes and Gating}
\label{sec:interface_ablation}
\begin{table}[!t]
\caption{Ablation of tactile routes and gating. WP: Wipe Plate; PT: Attach Pipette Tip; OM: Insert Optical Module; CP: Cap Pen; TT: Insert Test Tube; LB: Screw Light Bulb. Avg. reports mean $\pm$ SD across three random seeds.}
\label{tab:representations}
\centering
\small
\setlength{\tabcolsep}{5pt}
\begin{tabular}{lccccccc}
\toprule
Tactile configuration & WP & PT & OM & CP & TT & LB & Avg.\\
\midrule
No tactile input & 31.7 & 16.7 & 25.0 & 48.3 & 75.0 & 50.0 & 41.1 $\pm$ 0.96\\
Context route only & 28.3 & 23.3 & 20.0 & 61.7 & 86.7 & 61.7 & 46.9 $\pm$ 0.48\\
Context route (contact-gated) & 30.0 & 20.0 & 20.0 & 56.7 & 78.3 & 53.3 & 43.1 $\pm$ 0.48\\
Refinement route only (ungated) & 25.0 & 15.0 & 23.3 & 38.3 & 76.7 & 53.3 & 38.6 $\pm$ 1.27\\
Refinement route only (gated) & 33.3 & 23.3 & 30.0 & 55.0 & 78.3 & 61.7 & 46.9 $\pm$ 0.96\\
Both routes (fixed gate) & 30.0 & 20.0 & 25.0 & 53.3 & 76.7 & 48.3 & 42.2 $\pm$ 0.48\\
Both routes (contact-gated) & 41.7 & 31.7 & 41.7 & 60.0 & 81.7 & 60.0 & 52.8 $\pm$ 0.96\\
Both routes (uncertainty-gated) & 40.0 & 26.7 & 40.0 & 61.7 & 80.0 & 60.0 & 51.4 $\pm$ 0.96\\
Both routes (w/o RAT) & 51.7 & 30.0 & 43.3 & 70.0 & 95.0 & 66.7 & 59.4 $\pm$ 1.27\\
Both routes (with RAT) & \textbf{60.0} & \textbf{43.3} & \textbf{58.3} & \textbf{91.7} & \textbf{98.3} & \textbf{70.0} & \textbf{70.3 $\pm$ 1.27}\\
\bottomrule
\end{tabular}
\end{table}

Table~\ref{tab:representations} compares tactile routes and gating with shared pretraining and post-training data. The contact-gated context and uncertainty-gated residual variants use our backbone. Context alone raises success from 41.1\% to 46.9\%. Contact-gating this route lowers success to 43.1\%, supporting persistent context. Ungated refinement achieves 38.6\%, below the no-tactile baseline, while our wrist-visual-conditioned gate raises it to 46.9\%.

With both routes, the learned, fixed, and contact-based gates are compared without RAT, achieving 59.4\%, 42.2\%, and 52.8\%, respectively. The uncertainty-gated residual variant achieves 51.4\% on the same backbone and datasets. These results support persistent context with selectively weighted dense updates. Adding RAT raises success to 70.3\%, a gain of 10.9 percentage points, supporting coordinated route training.

\subsection{Route-Aware Tactile Pretraining}
\label{sec:rat_ablation}
Table~\ref{tab:rat} compares RAT with five alternative pretraining strategies. \emph{Full-tactile-only} keeps $(m_c,m_r)=(1,1)$ throughout. \emph{Whole-modality dropout} samples $(0,0)$ and $(1,1)$ with equal probability. \emph{Refinement-preserving sampling} uniformly samples $\{(0,0),(0,1),(1,1)\}$. \emph{Independent route dropout} independently drops the context and refinement routes with probabilities $(p_c,p_r)=(1/2,1/2)$ or $(1/3,2/3)$. RAT uniformly samples $\{(0,0),(1,0),(1,1)\}$. The $(1/3,2/3)$ independent variant matches RAT's marginal dropout probabilities but still samples the refinement-without-context state $(0,1)$ with probability $1/9$. Both tactile routes are enabled during post-training and evaluation for all strategies. 

\begin{table}[!t]
\caption{Ablation of pretraining route selection. Success rates (\%) measure full-task completion. Task abbreviations follow Table~\ref{tab:representations}. Probability pairs denote context and refinement dropout probabilities, respectively. Avg. reports mean $\pm$ SD across three random seeds.}
\label{tab:rat}
\centering
\small
\setlength{\tabcolsep}{3pt}
\begin{tabular}{lccccccc}
\toprule
Pretraining strategy & WP & PT & OM & CP & TT & LB & Avg.\\
\midrule
Full-tactile-only training & 51.7 & 30.0 & 43.3 & 70.0 & 95.0 & 66.7 & 59.4 $\pm$ 1.27\\
Whole-modality dropout & 48.3 & 35.0 & 50.0 & 76.7 & \textbf{98.3} & 68.3 & 62.8 $\pm$ 0.96\\
Refinement-preserving sampling & 45.0 & 23.3 & 55.0 & 71.7 & \textbf{98.3} & 65.0 & 59.7 $\pm$ 1.27\\
Independent route dropout (1/2, 1/2) & 56.7 & 35.0 & 56.7 & 78.3 & 93.3 & 68.3 & 64.7 $\pm$ 0.48\\
Independent route dropout (1/3, 2/3) & 55.0 & 36.7 & 53.3 & 85.0 & 95.0 & 68.3 & 65.6 $\pm$ 0.48\\
Route-aware tactile pretraining & \textbf{60.0} & \textbf{43.3} & \textbf{58.3} & \textbf{91.7} & \textbf{98.3} & \textbf{70.0} & \textbf{70.3 $\pm$ 1.27}\\
\bottomrule
\end{tabular}
\end{table}

RAT achieves 70.3\% average success, exceeding full-tactile-only training, whole-modality dropout, and refinement-preserving sampling by 10.9, 7.5, and 10.6 percentage points, respectively. Independent route dropout achieves 64.7\% with $(1/2,1/2)$ and 65.6\% with $(1/3,2/3)$, remaining 4.7 percentage points below RAT even when marginal dropout probabilities match. This supports RAT's joint route design beyond individual dropout frequencies, consistent with training context independently of refinement while retaining it whenever refinement is enabled.

\subsection{Spatial Granularity of Tactile Representations}
\label{sec:granularity}

\begin{figure}[!t]
\centering
\includegraphics[width=\linewidth]{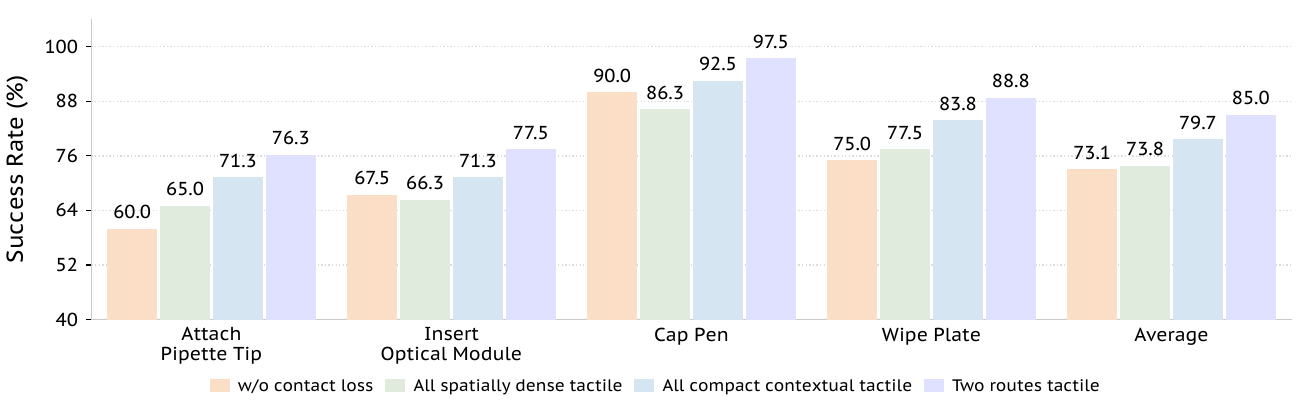}
\caption{Spatial-granularity ablation across four tasks. Each task bar averages success over its four substages; the final group reports the average across tasks.}
\label{fig:granularity}
\end{figure}

To examine tactile spatial granularity, we divide four tasks into four substages and conduct 20 rollouts per task, yielding 80 substage evaluations per task to measure intermediate progress. Figure~\ref{fig:granularity} compares spatial-granularity assignments to the two interfaces. Using the compact contextual tactile representation for VLM context and the spatially dense tactile representation for action refinement achieves 85.0\% average stage success, versus 73.8\% for uniformly dense and 79.7\% for uniformly compact representations, with the highest score on every task. This supports compact representations for VLM context and spatial detail for action refinement. Removing contact-state classification loss reduces average stage success to 73.1\%, indicating that contact supervision also contributes to representation learning.

\subsection{Generalization}
\label{sec:generalization}

\begin{figure}[!t]
\centering
\includegraphics[width=\linewidth]{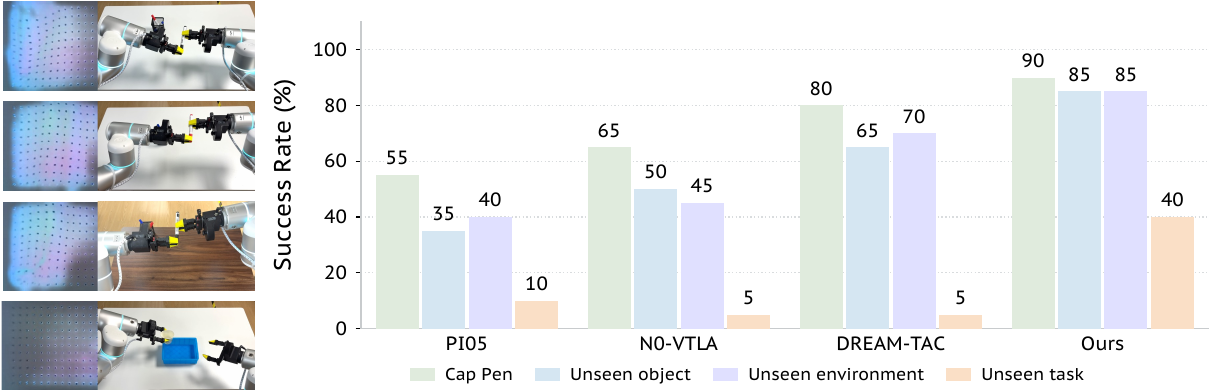}
\caption{Generalization to appearance changes in pen capping and an unseen paper-cup placement task. Left: visual and tactile observations. Right: success rates.}
\label{fig:generalization}
\end{figure}

Figure~\ref{fig:generalization} evaluates pen capping with an unseen pen color or a changed background, altering visual appearance while preserving the underlying contact interaction. The tactile observations remain structurally similar across these settings, providing stable contact information despite visual changes. \model{} achieves 85\% success in both settings, compared with 90\% in the original setting. Dream-Tac drops from 80\% to 65\% and 70\%, leaving gaps of 20 and 15 percentage points, respectively. These results demonstrate generalization to visual appearance changes when contact interaction remains similar.

We further evaluate an unseen task of placing a paper cup into a box without damaging it, using no task-specific demonstrations or fine-tuning. \model{} achieves 40\% success (Figure~\ref{fig:generalization}), compared with 10\% for $\pi_{0.5}$ and 5\% for both N$_0$-VTLA and Dream-Tac. This supports generalization to fragile-object manipulation, where tactile feedback can help balance grasp stability and gentle handling.

\subsection{Analysis of Tactile Context Representation}
\label{sec:future}
\begin{figure}[!t]
\centering
\begin{minipage}[t]{0.38\linewidth}
\vspace{0pt}
\centering
\includegraphics[width=\linewidth]{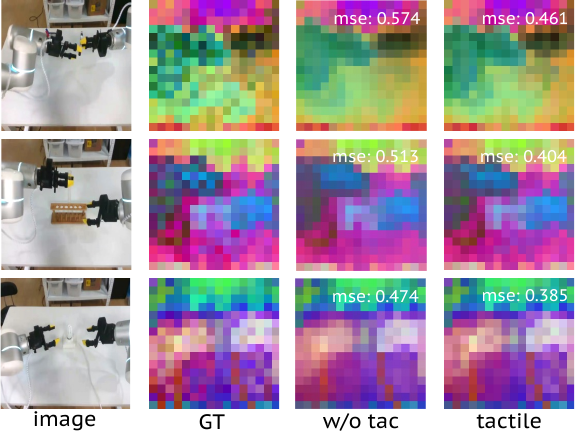}
\caption{Future latent prediction. Columns show the image, V-JEPA GT, and predictions without and with tactile modulation.}
\label{fig:future}
\end{minipage}\hfill
\begin{minipage}[t]{0.60\linewidth}
\vspace{0pt}
\centering
\captionof{table}{Future-prediction ablation: task success (\%). Avg. reports mean $\pm$ SD across three seeds. Task abbreviations follow Table~\ref{tab:representations}.}
\label{tab:future_success}
{\footnotesize
\setlength{\tabcolsep}{2pt}
\begin{tabular}{@{}lccccc@{}}
\toprule
Method & WP & PT & OM & CP & Avg.\\
\midrule
w/o future prediction & 51.7 & 31.7 & 46.7 & 73.3 & 50.8 $\pm$ 1.44\\
w/o tactile modulation & 53.3 & 40.0 & 51.7 & 81.7 & 56.7 $\pm$ 0.72\\
\model{} & \textbf{60.0} & \textbf{43.3} & \textbf{58.3} & \textbf{91.7} & \textbf{63.3 $\pm$ 1.44}\\
\bottomrule
\end{tabular}\par}
\vspace{0.6em}
\captionof{table}{Offline future latent MSE on 20 trajectories per task. Lower is better.}
\label{tab:future_mse}
{\footnotesize
\setlength{\tabcolsep}{2pt}
\begin{tabular}{@{}lccccc@{}}
\toprule
Method & WP & PT & OM & CP & Avg.\\
\midrule
w/o tactile modulation & 0.552 & 0.510 & 0.543 & 0.532 & 0.534\\
\model{} & 0.436 & 0.408 & 0.415 & 0.423 & 0.421\\
\bottomrule
\end{tabular}\par}
\end{minipage}
\end{figure}

Table~\ref{tab:future_success} tests the contribution of predictive context to control. The variant without tactile modulation removes the affine conditioning in Eq.~\ref{eq:adaption} while retaining tactile tokens in the VLM prefix. Disabling the future loss and prediction head while retaining future-task tokens yields 50.8\% average success. Future prediction without tactile modulation achieves 56.7\%. The full model reaches 63.3\%, improving over these variants by 12.5 and 6.6 percentage points, respectively.

Figure~\ref{fig:future} compares future latent predictions using the same PCA projection and color normalization. Offline evaluation on 20 trajectories per task (Table~\ref{tab:future_mse}) shows that tactile modulation reduces MSE on all four tasks, lowering the average from 0.534 to 0.421. With tactile tokens retained in both variants, this supports their explicit modulation of future prediction.

\subsection{Analysis of Action Refinement}
\label{sec:action_refinement}
\begin{figure}[!t]
\centering
\includegraphics[width=\linewidth]{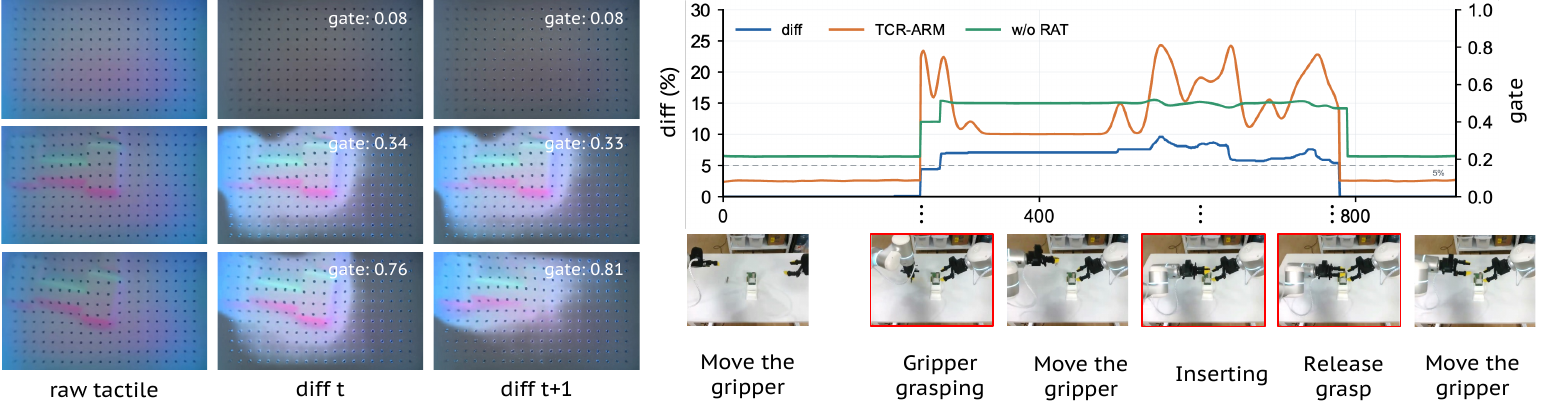}
\caption{Action refinement. Left: tactile observations and difference maps with gate values under no contact, static contact, and dynamic contact. Right: a rollout with tactile differences (left axis), gates (right axis), and event frames. The dashed line marks the 5\% contact-label threshold.}
\label{fig:action_refinement}
\end{figure}

Figure~\ref{fig:action_refinement} (left) shows tactile observations and difference maps at $t$ and $t+1$. Gate values are low without contact (0.08/0.08), moderate during static contact (0.34/0.33), and higher during dynamic contact (0.76/0.81), consistent with selective local refinement. The compact context route remains available independently of this gate, preserving contact-state information even when local updates are attenuated.

The right panel follows a complete rollout. Tactile differences above 5\% relative to a static reference define contact labels, without directly controlling the learned gate. Both policies increase their gates during contact. In this rollout, \model{} more strongly suppresses tactile residuals during no-contact motion and shows larger peaks around grasping and dynamic insertion, with lower values during stable contact. The variant without RAT also gates effectively but varies less within contact. This behavior complements Table~\ref{tab:rat}, supporting RAT for finer regulation of dense refinement while compact tactile context remains available.

\FloatBarrier
\section{Conclusion}
\label{sec:conclusion}
We present \model{}, a VLA policy that coordinates persistent tactile context and selective action refinement through complementary interfaces and RAT. A shared encoder supplies a compact contextual tactile representation to the VLM and a spatially dense tactile representation for gated wrist-token updates in the action expert. RAT encodes an asymmetric dependency between these interfaces, training context without refinement while retaining it whenever refinement is enabled. Across six contact-rich tasks, \model{} achieves 70.3\% average success, exceeding the strongest evaluated baseline by 15.9 percentage points. RAT improves success by 10.9 percentage points over full-tactile-only training and by 4.7 points over independent route dropout with matched marginal probabilities. Without our tactile pretraining corpus, the model still achieves 64.4\% average success. Prediction ablations and rollout analysis further support the complementary roles of predictive context and selective local refinement. Our results support keeping tactile context persistently available, applying local tactile updates selectively, and training the two interfaces for these roles through route-aware pretraining.

\bibliography{tcrarm_references}
\bibliographystyle{iclr2027_conference}
\end{document}